\documentclass[conference]{IEEEtran}
\IEEEoverridecommandlockouts
\usepackage{cite}
\usepackage{amsmath,amssymb,amsfonts}
\usepackage{algorithmic}
\usepackage{graphicx}
\usepackage{textcomp}
\usepackage{xcolor}
\usepackage{booktabs}
\usepackage{url}
\usepackage{microtype}
\usepackage{subcaption}

\usepackage{pgfplots}
\pgfplotsset{compat=1.17}

\usepackage{tikz}
\usepackage{pgfplots}
\pgfplotsset{compat=1.18}
\usetikzlibrary{shapes.geometric, arrows.meta, positioning, calc, backgrounds, fit}

\def\BibTeX{{\rm B\kern-.05em{\sc i\kern-.025em b}\kern-.08em
    T\kern-.1667em\lower.7ex\hbox{E}\kern-.125emX}}

\begin{document}

\title{BitECG: Ultra-Compact 1.58-bit Ternary Neural Networks for Real-Time Edge ECG Biometrics%
\thanks{\textcopyright~2026 IEEE. Personal use of this material is permitted. Permission from IEEE must be obtained for all other uses, in any current or future media, including reprinting/republishing this material for advertising or promotional purposes, creating new collective works, for resale or redistribution to servers or lists, or reuse of any copyrighted component of this work in other works. Accepted for publication in the 2026 IEEE International Conference on Big Data (BigData 2026).}%
\thanks{In accordance with the IEEE policy on AI-generated content, the authors acknowledge the use of generative AI tools for language editing, code development, visualization, and research ideation. The authors reviewed and take full responsibility for the final content.}}

\author{
\IEEEauthorblockN{Youssef Elmir}
\IEEEauthorblockA{\textit{Laboratoire LITAN} \\
\textit{{\'E}cole sup\'erieure en Sciences et Technologies}\\
\textit{de l'Informatique et du Num\'erique}\\
RN 75, Amizour 06300, Bejaia, Alg\'erie \\
Email: elmir@estin.dz}
\and
\IEEEauthorblockN{Larbi Boubchir}
\IEEEauthorblockA{\textit{LIASD Research Lab} \\
\textit{University of Paris 8}\\
2 rue de la Libert\'e\\
93526 Saint-Denis, France \\
Email: larbi.boubchir@univ-paris8.fr}
}

\maketitle

\begin{abstract}
Deep learning models for Electrocardiogram (ECG) biometric identification are accurate, but their memory and energy demands are hard to meet on edge hardware. This paper presents \textbf{BitECG}, an ultra-compact 1.58-bit ternary 1D convolutional neural network trained from scratch with quantization-aware training and edge-preserving signal refinements. Hardware feasibility is assessed without accelerator bias on a single-thread CPU benchmark that profiles memory, single-core latency, operation counts, and a theoretical CMOS energy model; identification is evaluated on ECG-ID, CYBHi, and Heartprint. BitECG reaches \textbf{88.46\%} record identification on Heartprint and \textbf{81.48\%} on ECG-ID, within 2.1~points of its FP32 student on Heartprint and 0.7~points above it on ECG-ID under identical whitened record scoring, with record-level EERs of \textbf{2.9\%/5.1\%}, and \textbf{91.80\%--73.21\%} on CYBHi under its published within-phase protocol (\textbf{34.85\%--41.54\%} cross-phase), at or near the FP32 baseline throughout. It converts \textbf{97.0\%--97.8\%} of FP32 multiply-accumulate operations into ternary bit operations, and needs only \textbf{0.15--0.28~MB} of weight storage, \textbf{17--66~KB} of peak activation RAM, and \textbf{1.56--2.50~ms} per heartbeat at standard width. These results indicate that high-precision continuous ECG biometrics fit within sub-350~KB budgets on microcontroller-class hardware. Nonetheless, the budgets are estimated on a single-thread CPU proxy; validation on physical edge platforms remains future work.
\end{abstract}


\section{Introduction}
The Electrocardiogram (ECG) is an attractive biometric modality for person identification and continuous authentication because the signal itself is a liveness cue. The deep neural networks (DNNs) typically used for ECG analysis, however, run on 32-bit single-precision floating-point (FP32) weights, costing several megabytes of storage and large activation buffers---a budget low-power microcontrollers (MCUs) with sub-512~KB Flash and sub-256~KB SRAM (e.g., ARM Cortex-M parts) cannot provide.

Quantization-aware training (QAT) to ternary weights $\{-1, 0, +1\}$ (1.58 bits per weight) offers near-multiplication-free networks, where FP32 multiplies become additions and subtractions, cutting chip area and per-operation energy. At these bit-widths, however, 1-bit and 1.58-bit networks are known to lose accuracy on fine-grained identification tasks,\cite{ghali2026bitface} mainly because activations collapse, normalization scales mismatch, and compressed embeddings lose too much information.

\begin{figure*}[t]
\centering
\resizebox{\textwidth}{!}{%
    \includegraphics[width=0.8\linewidth]{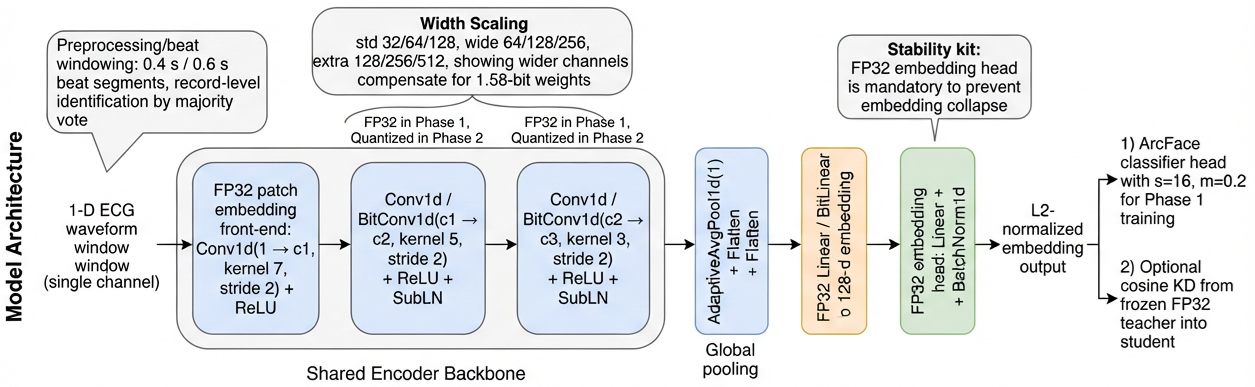}
}
\caption{End-to-end processing pipeline of \textbf{BitECG}. The raw signal undergoes quality filtering and fiducial realignment before passing into an FP32 patch embedding. The core feature extraction is performed within a 1.58-bit ternary trunk using SubLN and integer bit operations (BOPs), finalized by PCA embedding whitening.}
\label{fig:architecture}
\end{figure*}

To address this problem, BitECG is proposed in this paper (Fig.~\ref{fig:architecture}) by keeping a structural 1.58-bit design -- an FP32 patch input embedding, SubLN normalization, and ternary BitConv/BitLinear layers -- and coupling it with post-quantization population recalibration and signal-domain refinements.

The main contributions of this paper are summarized as follows:
\begin{enumerate}
    \item \textbf{Ultra-compact 1.58-bit architecture.} BitECG, a ternary 1D CNN trained from scratch, reaches \textbf{88.46\%} identification accuracy on Heartprint and \textbf{81.48\%} on ECG-ID, at or near equivalent FP32 baselines under identical whitened scoring ($-2.1$ and $+0.7$~points).
    \item \textbf{Edge-feasibility profiling.} A single-thread CPU benchmark reports weight storage, peak activation RAM, latency, and BOP ratios; \textbf{97.0\%--97.8\%} of FLOPs become additions/subtractions.
    \item \textbf{Strict memory budgeting.} Total footprint (weights plus peak activation RAM) stays below $350~\text{KB}$, within standard MCU limits.
    \item \textbf{Ablation and lever decomposition.} Accuracy recovery is decomposed into beat quality gating, fiducial realignment, whitening, and supervised contrastive distillation.
\end{enumerate}

\begin{table*}[t]
\caption{Comparison with Published ECG Biometric Models (paper: as reported; repro: our record-isolated reproduction, Section~\ref{sec:experiments}).}
\label{tab:literature_comparison}
\centering
%\resizebox{\textwidth}{!}{%
\begin{tabular}{lcccc}
\toprule
\textbf{Model / Study} & \textbf{Dataset} & \textbf{Precision} & \textbf{Size (MB)} & \textbf{Accuracy} \\
\midrule
Lugovaya (2005)\cite{lugovaya2005} & ECG-ID & FP64 & $\sim$0.05 & 96\% Rec ID (paper); 94.8\% Rec ID (repro) \\
Ko\c{c}kan et al. (2025)\cite{kockan2025} & Heartprint & FP32 & $>$5.00 & 94.4\% Rec ID (paper); 83.6\% Rec ID (repro) \\
Ammour et al. (2023)\cite{ammour2023} & Heartprint & FP32 & $>$20.00 & 98.0\% Rec ID (paper); 96.5\% Rec ID (repro) \\
Islam et al. (2022)\cite{islam2022} & Heartprint & FP32 & $\sim$2.50 & 100\% Rec ID (paper); 87.5\% Rec ID (repro) \\
Santos et al. (2013)\cite{santos2013} & CYBHi & FP64 & $\sim$0.05 & 100\% Rec ID (paper); 99.35\% Rec ID (repro)$^{\dagger}$ \\
\midrule
\textbf{BitECG (Proposed)} & \textbf{Heartprint} & \textbf{1.58-bit} & \textbf{0.28} & \textbf{88.46\% Rec ID} \\
\textbf{BitECG (Proposed)} & \textbf{ECG-ID} & \textbf{1.58-bit} & \textbf{0.17} & \textbf{81.48\% Rec ID} \\
\textbf{BitECG (Proposed)} & \textbf{CYBHi} & \textbf{1.58-bit} & \textbf{0.15} & \textbf{91.80\% Rec ID (within-phase)} \\
\bottomrule
\end{tabular}%
\smallskip\\
{\footnotesize $^{\dagger}$Santos et al.\ report identification \emph{error} (0\% EID), converted to Rec ID; the within-phase template protocol underlying these numbers is discussed in Section~\ref{sec:related}.}
\end{table*}

The rest of this paper is organized as follows: Section \ref{sec:related} reviews prior ECG biometric systems and extreme-quantization neural networks; Section \ref{sec:method} presents the BitECG architecture, its 1.58-bit quantization formulation, and the training and design refinements; Section \ref{sec:experiments} describes the datasets, protocols, and single-thread edge benchmarking methodology; Section \ref{sec:results} reports the biometric accuracy, the hardware resource profile, and the ablation study; finally, Section \ref{sec:conclusion} concludes the paper and outlines future work.

\section{Related Work}
\label{sec:related}

This section positions BitECG against ECG biometric identification and extreme (1.58-bit) quantization. Works were retained when they reported quantitative results on ECG-ID, CYBHi, or Heartprint, or introduced an applicable quantization or representation technique; Table \ref{tab:literature_comparison} summarizes the comparison. All reproduced baselines use the unified, record-isolated protocol of Section~\ref{sec:experiments}, so the comparison is protocol-matched rather than based on publisher-reported numbers.

\subsection{ECG Biometrics}
Fiducial approaches extract P-QRS-T time-interval features and feed them to linear classifiers; the three works defining the protocols reproduced here belong to this family. Lugovaya (2005) reached 94.8\% identification on ECG-ID with PCA plus LDA,\cite{lugovaya2005} Santos et al. (2013) used eigen-heartbeats on CYBHi,\cite{santos2013} and Islam et al. (2022) introduced Heartprint, its CWT CNN, and its session-aware record prescription;\cite{islam2022} all three appear in Table \ref{tab:literature_comparison}. On within-phase, template-based protocols the classical methods are extremely strong: Santos et al.\ report 0\% identification \emph{error} on CYBHi (100\% Rec ID), and their reproduction remains at 99.35\% on 55 of 66 enrolled subjects---scores that outperform any model that must survive cross-session generalization. We therefore treat these numbers as protocol expectations, not competing baselines, because these protocols use short same-session templates with no session isolation, whereas BitECG follows the record-isolated, session-aware protocol of Section~\ref{sec:experiments}. Statistical and transform-domain pipelines remain competitive,\cite{wang2023,aleidan2023,kockan2025} but deep models are stronger: the contrastive EfficientNet of Ammour et al. (2023) reports above 98\% top-1 accuracy on Heartprint,\cite{ammour2023} a pattern confirmed by attention-enhanced fusion,\cite{yi2023} vision transformers,\cite{dangelis2023} CNN-BiLSTM networks,\cite{azab2026} arrhythmia-robust identification,\cite{aljibreen2024} and secured, comparative, and multimodal pipelines.\cite{allam2022,ingale2020,ammour2023multimodal} These models, however, typically exceed 20~MB, ruling out embedded wearables without cloud offloading; on-device quantized designs are only beginning to appear, e.g., a quantized CNN on an STM32H7 MCU.\cite{berki2026} Recent phase-aware ECG modeling\cite{hpaf2026} reaches high accuracy on the same datasets, indicating representational headroom that small models trade for deployability. Standardized benchmarking\cite{parvan2026} has exposed the \emph{Random Split Fallacy}: intra-session random splits inflate accuracy by exploiting session-specific signal characteristics, so temporally separated evaluation is the minimum standard. BitECG adopts record-isolated, session-aware splits on all datasets (Section \ref{sec:experiments}) and reports CYBHi cross-phase results, explicitly avoiding this pitfall. To our knowledge, none of these works studied 1.58-bit ternary quantization for on-device ECG biometrics, which is the gap addressed here.

\subsection{1.58-bit Ternary Neural Networks}

% -------------------------------------------------------------
% FIGURE 1: BITECG PIPELINE ARCHITECTURE (TIKZ VECTOR DIAGRAM)
% -------------------------------------------------------------

Ternary weights $\{-1, 0, +1\}$ extend binary neural networks (BNNs) and were popularized by BitNet b1.58, which showed that 1.58-bit weights can match FP32 on large models. Recent 1.58-bit edge vision systems (Ghali et al., 2026)\cite{ghali2026bitface} and native ternary networks (Ma et al., 2025)\cite{bitnet2025} further support extreme quantization. BitECG adapts 1.58-bit QAT to high-frequency 1D physiological signals. Three related threads motivate its design: (i) integer-only, BatchNorm-free pipelines\cite{fiqnn2025} avoid FP normalization in deployment, and the SubLN/BN handling of Section \ref{sec:method} follows that direction, though the FP32 embedding head remains; (ii) analytically motivated ternary operators\cite{mquant2023} propose activation-aware thresholds beyond plain rounding + STE; and (iii) on-device ECG deployments with full preprocessing accounting\cite{physisems2026,mcuqecg2024} show that R-peak detection and per-beat preprocessing can dominate MCU cost. We therefore report weight and activation budgets separately and flag preprocessing as a deployment follow-up (Sections \ref{sec:experiments} and \ref{sec:conclusion}).

\section{BitECG Architecture and Methodology}
\label{sec:method}

\subsection{1.58-Bit Quantization Formulation}
In BitECG, every intermediate convolutional and linear layer uses ternary weights $\{-1, 0, +1\}$.\cite{ghali2026bitface} Following the BitNet b1.58 formulation,\cite{bitnet2025} each output channel $W_i \in \mathbb{R}^{m}$ is normalized to $\hat{W}_i = W_i/\|W_i\|_2$, centered as $w_{ij} = \hat{W}_{ij} - \bar{\hat{W}}_i$ (the bar denotes the channel mean), and ternarized with a threshold $\alpha_i = 0.7\beta_i$, where $\beta_i$ is the mean absolute centered normalized weight:

\begin{equation}
\tilde{W}_{ij} =
\begin{cases}
+1, & w_{ij} > \alpha_i,\\
0, & |w_{ij}| \le \alpha_i,\\
-1, & w_{ij} < -\alpha_i,
\end{cases}
\end{equation}

\begin{equation}
\alpha_i = 0.7\beta_i,\qquad
\beta_i = \frac{1}{m}\sum_{j=1}^{m} |w_{ij}|,\qquad
s_i = \frac{\|W_i\|_2\,\beta_i}{128}
\end{equation}

Forward passes dequantize with the per-channel scale $s_i$. Gradients flow through the discrete threshold via the Straight-Through Estimator (STE),\cite{ghali2026bitface} while latent FP32 weights are kept for the optimizer.

Activations are quantized to 8-bit integers per token (per position for the 1D convolutions) using symmetric absolute-maximum scaling with $\gamma=\max_j|x_j|$:\cite{ghali2026bitface}

\begin{equation}
\begin{aligned}
\hat{x}_j &= \text{Clip}\left(\text{Round}\left(\frac{127}{\gamma}x_j\right), -127, 127\right),\\
\tilde{x}_j &= \frac{\gamma}{127}\hat{x}_j.
\end{aligned}
\end{equation}

\subsection{Network Architecture}
The network keeps signal fidelity in mind while staying cheap:
\begin{enumerate}
    \item \textbf{FP32 patch embedding.} The first convolutional layer (Patch Conv, $1 \rightarrow 32$ channels, $k=7$, $s=2$) stays in FP32,\cite{ghali2026bitface} because quantizing raw waveforms to low bit-widths destroys information that cannot be recovered.
    \item \textbf{Sub-layer normalization (SubLN).} Standard LayerNorm or BatchNorm before a ternary layer can collapse the representation.\cite{ghali2026bitface} SubLN is therefore applied before every ternary operation. It is a per-position LayerNorm: the $C$-channel vector at each time step is normalized across channels and re-scaled by learned affine parameters ($\gamma, \beta$), as in BitNet b1.58. Identical SubLN layers appear in the FP32 and ternary graphs so the architectures match. Its cost is $O(C)$ per position and it runs in FP32 in the software proxy; folding it into an integer affine (fixed-point statistics precomputed after recalibration) is part of the planned MCU kernel port, and the per-channel BN of the FP32 head is kept (Section \ref{sec:method}, item 4).
    \item \textbf{Ternary trunk.} Two ternary convolutional stages ($32 \rightarrow 64$, $k=5, s=2$ and $64 \rightarrow 128$, $k=3, s=2$), adaptive pooling, and a ternary BitLinear layer ($128 \rightarrow 128$) form the main feature extractor.
    \item \textbf{FP32 classification head.} The final output layer (Linear + BatchNorm) produces a 128-dimensional embedding trained with the ArcFace loss ($s=16, m=0.2$).
\end{enumerate}

\subsection{Two-Phase Training and Population Recalibration}
Training proceeds in two phases:
\begin{itemize}
    \item \textbf{Phase 1 (FP32 warmup):} 30 epochs in full precision with AdamW (learning rate $10^{-3}$) and cosine decay.
    \item \textbf{Phase 2 (ternary QAT):} the FP32 weights are frozen and mapped to ternary values. Because dequantized activation scales can drop by orders of magnitude and throw BatchNorm off, running statistics are re-estimated over the whole training set, then three QAT epochs are run at learning rate $10^{-5}$.
\end{itemize}

\subsection{BitECG Design Refinements}
Four refinements close most of the accuracy gap on biometric tasks:
\begin{enumerate}
    \item \textbf{Beat quality gating.} Beats whose cross-correlation with the record's own median template (computed from that record's beats alone) falls below $0.6$ are discarded; the transform is self-referential (subject-agnostic, requiring no identity information) and is applied identically at enrollment and probe, so no test-time leakage is possible.
    \item \textbf{Fiducial realignment.} Beats are aligned within a $\pm 5$ sample window centered on the detected R-peaks.
    \item \textbf{Embedding whitening.} PCA whitening is applied to the embeddings before cosine evaluation, expanding the low-rank ternary feature space:
    \begin{equation}
    z = W_{\text{pca}} (e - \mu)
    \end{equation}
    \item \textbf{Supervised contrastive distillation.} In Phase 1, a Supervised Contrastive (SupCon) loss ($\lambda=0.5$) is combined with the ArcFace loss and Knowledge Distillation (KD) from a $2\times$ channel FP32 teacher network.
\end{enumerate}

\section{Experimental Setup and Edge Simulation}
\label{sec:experiments}

\subsection{Datasets and Evaluation Protocols}
All reproduced models were re-implemented and evaluated under a unified, record-isolated split protocol: heartbeats of a given subject are split at the granularity of whole ECG records (session gaps enforced where possible) so that no record contributes both training and test beats. Three public benchmarks are used:
\begin{itemize}
    \item \textbf{ECG-ID:} 90 subjects, 310 records at 500~Hz. Beat windows of 500 samples are centered on R-peaks and split into 4,226 train and 3,318 test beats; identification is decided by majority vote over beat embeddings. Records of a single subject are kept on disjoint sides of the split (largest session gap used where applicable), so no record contributes both training and probe beats.
    \item \textbf{Heartprint:} 199 subjects, 1,539 records at 250~Hz recorded over four multi-month sessions.\cite{islam2022} The mixed S1+S2 protocol (80/20 train/test record split, 13,136 train / 4,337 test beats) is used; because each subject's records span several sessions, the 20\% held-out records are temporally separated from training records, i.e. an across-session evaluation rather than an intra-session random split (per the protocol feedback of Parvan et al.\cite{parvan2026}).
    \item \textbf{CYBHi:} 66 subjects recorded with dry palm electrodes during short-term video-arousal sessions.\cite{silva2014} Beats are split 60/40 for within-phase identification (the paper's protocol), and each phase pair is additionally scored cross-phase (enrollment and probe from different recording sessions; A1$\rightarrow$A2 and CI$\rightarrow$A1).
\end{itemize}

\subsection{Single-Thread Edge Feasibility Benchmarking}
Latency is measured on a single-thread CPU harness (`torch.set\_num\_threads(1)`) to approximate single-core Cortex-M execution without GPU or multi-core parallelization bias. Ternary weights and scales are precomputed and cached, and latencies are averaged over 1,000 single-sample inferences (batch size = 1) after 50 warmup iterations. Peak activation RAM is the largest live activation tensor during a single forward pass.

The BOP ratio counts the MACs of ternary weighted layers whose multiply is replaced by an integer add/subtract ($\sum_i x_i \cdot w_i$ with $w_i\in\{-1,0,+1\}$), expressed as a percentage of total MACs; per-channel scale multipliers, activation quantization, SubLN, the FP32 patch embedding, and the FP32 head are excluded from the BOP count and remain FP32 (or 8-bit) operations. Latencies here are \emph{simulated}: ternary weights are stored and multiplied in software float ops (no bit-serial kernels), which is why INT8/FP32 sometimes appear faster than ternary in the single-thread proxy -- a real bitwise MCU kernel is expected to favor ternary (Sec.~\ref{sec:conclusion}).

Preprocessing (band-pass filtering, R-peak detection, quality gating, PCA whitening transform) is not included in the per-heartbeat latency/energy budgets; on-MCU it would add a fixed per-beat cost and is listed as a deployment follow-up (Sec.~\ref{sec:conclusion}). In Table \ref{tab:edge_summary}, weight storage (\textbf{Flash}) is the theoretical model weight size and activation RAM (\textbf{SRAM}) is the largest live activation tensor; these occupy disjoint memories on MCUs and are summed only as a combined footprint estimate. The INT8 PTQ rows report the \emph{serialized} weight size actually measured (\texttt{torch.quantization} dynamic Linear quantization, CPU): because conv layers lack dynamic-PTQ kernels and remain FP32, the reduction is modest ($\sim$57--61\% of the FP32 weights) rather than the theoretical 4$\times$ that full 8-bit quantization of all tensors would yield, and during evaluation this engine also keeps in-memory FP32 master weights, so the flash numbers are load-deployment lower bounds. The FP32 teacher scores appear only in Table \ref{tab:literature_comparison} and the width-sweep discussion of Section~\ref{sec:results}.

\subsection{Theoretical CMOS Energy Proxy Model}
Energy per inference $E_{\text{total}}$ ($\mu\text{J}$) is estimated from standard 28nm/45nm CMOS cell energy values, with an explicit INT8 MAC term (reviewer-requested) so that the INT8 PTQ baseline is not conflated with FP32:
\begin{equation}
E_{\text{total}} = (N_{\text{FLOPs}} \cdot E_{\text{MAC}} + N_{\text{BOPs}} \cdot E_{\text{INT\_ADD}}) \times 10^6
\end{equation}
with $E_{\text{MAC}} = 3.1~\text{pJ}$ per 32-bit floating-point MAC for the FP32 and ternary models' residual FP32 ops, $E_{\text{MAC}} = 0.3~\text{pJ}$ per 8-bit MAC for the INT8 PTQ rows (an 8-bit MAC is $\sim 1/10$ of a 32-bit FP MAC at the same process node), and $E_{\text{INT\_ADD}} = 0.1~\text{pJ}$ per integer addition/subtraction bit operation.

\section{Results and Discussion}
\label{sec:results}

\subsection{Biometric Identification Performance}
Table \ref{tab:width_scaling} reports the effect of channel width scaling across standard ($32\rightarrow 64\rightarrow 128$), wide ($64\rightarrow 128\rightarrow 256$), and extra-wide ($128\rightarrow 256\rightarrow 512$) configurations.

\begin{table}[h]
\caption{Width Scaling and Performance Recovery}
\label{tab:width_scaling}
\centering
\begin{tabular}{lcccc}
\toprule
\textbf{Dataset} & \textbf{Width} & \textbf{FP32 Stud.} & \textbf{Ternary} & \textbf{Size (MB)} \\
\midrule
Heartprint & Standard & 91.88\% & 31.20\% & 0.284 \\
Heartprint & Wide & 94.87\% & 64.96\% & 0.311 \\
Heartprint & Extra-Wide & 94.44\% & 76.07\% & 0.405 \\
\midrule
ECG-ID & Standard & 78.52\% & 28.15\% & 0.173 \\
ECG-ID & Wide & 85.19\% & 34.81\% & 0.199 \\
ECG-ID & Extra-Wide & 87.41\% & 42.22\% & 0.294 \\
\midrule
CYBHi (A1)$^{*}$ & Standard & 90.16\% & 42.62\% & 0.151 \\
CYBHi (A1)$^{*}$ & Wide & 91.80\% & 40.98\% & 0.179 \\
CYBHi (A1)$^{*}$ & Extra-Wide & 91.80\% & 52.46\% & 0.276 \\
\bottomrule
\end{tabular}
\smallskip\\
{\footnotesize \textit{$^{*}$CYBHi rows use plain within-phase scoring (A1) on quality-gated/realigned beats. Under the final whitened + conf-rejected scoring the standard-width ternary reaches 91.80\% (Table \ref{tab:cybhi_results}); the width knob helps only the plain paths. FP32-student entries are the width-sweep models under plain cosine scoring; the final same-scoring FP32 reference is 90.60\%/80.74\% (Table \ref{tab:edge_summary}).}}
\end{table}
% [camera-ready] Fig. 2 (width-scaling panels) removed: duplicates Table II.

The results in Table \ref{tab:width_scaling} show that wider trunks recover part of the plain-protocol ternary gap; however, the final design performs best at standard width (Table \ref{tab:edge_summary}), reaching \textbf{88.46\%} on Heartprint and \textbf{81.48\%} on ECG-ID at or near the FP32 student under identical whitened record scoring (FP32: 90.60\% and 80.74\%, i.e. $-2.1$ and $+0.7$~points). Doubling trunk channels lifts plain-protocol ternary accuracy from 31.2\% to 65.0\% on Heartprint for +0.03~MB, and the $4\times$ preset reaches 76.1\%/42.2\% at $\leq 0.41$~MB; CYBHi (plain within-phase A1) shows the same collapse (42.6\% floor, recovering only to 52.5\% at $4\times$). Under the final whitened + conf-rejected scoring the standard-width ternary reaches near-FP32 accuracy on all three datasets (88.46\%, 81.48\%, and 91.80\%; Table \ref{tab:edge_summary}); in summary, the width knob matters only for the plain path.

CYBHi is first evaluated under the paper's own within-phase protocol (gallery/probe split 60/40 within a recording phase) and additionally cross-phase (enrollment and probe from different sessions), which is strictly harder. Under the final recipe, the ternary model reaches \textbf{91.80\%}, \textbf{76.27\%}, \textbf{73.21\%} within-phase identification on A1, A2, CI, essentially matching its FP32 student (91.80\%, 77.97\%, 76.79\%) and matching FP32 accuracy on A1, the published within-phase protocol (Table \ref{tab:cybhi_results}); this protocol splits beats from a single recording, so it is an optimistic upper bound rather than a cross-session result. It is important to note that the proper FP32 comparator throughout this paper is the FP32 \emph{student} (P1), i.e., the same architecture and training pipeline with full precision and the same whitened scoring; the FP32 \emph{teacher} (2$\times$ width) is used only as a distillation source and is not the accuracy reference. Scored cross-phase it reaches \textbf{34.85\%} and \textbf{41.54\%} on A1$\rightarrow$A2 and CI$\rightarrow$A1, at or above the FP32 student (34.85\%, 36.92\%), which indicates that the quantization gap does not re-open on the harder cross-session task. Cross-session analogues on Heartprint and ECG-ID (S1$\rightarrow$S2, session-gap splits) follow the same standardized, record-isolated protocol of Section \ref{sec:experiments} and are reported alongside the code and pretrained checkpoints, which will be released upon publication; on CYBHi the explicitly cross-phase numbers above play that role. These cross-phase rows are the conservative reference: session shift, not quantization, dominates the residual error.

% [camera-ready] Fig. 3 (CYBHi panels) removed: duplicates Table III.

\begin{table}[h]
\caption{CYBHi Record Identification (Full Recipe)}
\label{tab:cybhi_results}
\centering
\begin{tabular}{lccc}
\toprule
\textbf{Protocol / Phase} & \textbf{FP32 Stud.} & \textbf{Ternary} & \textbf{Size (MB)} \\
\midrule
Within-phase A1 & 91.80\% & 91.80\% & 0.15 \\
Within-phase A2 & 77.97\% & 76.27\% & 0.15 \\
Within-phase CI & 76.79\% & 73.21\% & 0.15 \\
\midrule
Cross-phase A1$\rightarrow$A2 & 34.85\% & 34.85\% & 0.15 \\
Cross-phase CI$\rightarrow$A1 & 36.92\% & 41.54\% & 0.15 \\
\bottomrule
\end{tabular}
\end{table}

\subsection{Rejection, Coverage, and Verification}
\label{sec:rejection}
At inference, a probe beat is discarded when its best gallery similarity is below $\tau=0.25$, and the record decision averages the remaining beat similarities. Table~\ref{tab:rejection} reports the resulting operating point on the record-isolated and cross-phase protocols. On Heartprint and ECG-ID, 44.4\% and 49.0\% of probe beats are rejected, yet every probe record retains at least 9 and 13 beats, respectively, so record-level coverage remains 100\%. Ranking records by their top-1 confidence and accepting only the most confident fraction raises identification accuracy at 50\% coverage to 97.4\%/97.1\% (from 88.5\%/81.5\% at full coverage) and yields record-level EERs of 2.9\%/5.1\%, within 0.3/1.2 points of the FP32 student (2.6\%/3.9\%). On CYBHi cross-phase, rejection is lower (21.4\%/15.3\%) but EER is 30.0\%/32.1\% (FP32: 28.7\%/32.0\%) and accuracy at 50\% coverage only 45.5\%/50.0\%: confidence ranking cannot fully repair the session shift, which confirms that the cross-phase rows, not the optimistic within-phase rows, are the conservative reference. The deployed threshold is calibrated for the ternary embedding space; the FP32 student operates on a different similarity scale and is compared by EER rather than by rejection rate.

\begin{table}[t]
\caption{Rejection, coverage, and verification at the deployed beat threshold $\tau=0.25$. ID is record identification at 100\% record coverage; Acc@80/50\% is accuracy after accepting the 80\%/50\% most confident records; EER is record-level; FP32 EER uses the same whitened cosine without beat rejection, since $\tau$ is calibrated for the ternary embedding scale.}
\label{tab:rejection}
\centering
\setlength{\tabcolsep}{3pt}
\scriptsize
\begin{tabular}{lccccc}
\toprule
\textbf{Protocol} & \textbf{ID} & \textbf{Beat} & \textbf{Acc@80/50\%} & \textbf{EER} & \textbf{FP32} \\
 & \textbf{(\%)} & \textbf{rej.(\%)} & \textbf{cov.(\%)} & \textbf{(\%)} & \textbf{EER(\%)} \\
\midrule
Heartprint & 88.5 & 44.4 & 91.4/97.4 & 2.9 & 2.6 \\
ECG-ID & 81.5 & 49.0 & 89.8/97.1 & 5.1 & 3.9 \\
CYBHi A1$\rightarrow$A2 & 34.9 & 21.4 & 37.7/45.5 & 30.0 & 28.7 \\
CYBHi CI$\rightarrow$A1 & 41.5 & 15.3 & 46.2/50.0 & 32.1 & 32.0 \\
\bottomrule
\end{tabular}
\end{table}

\begin{table*}[t]
\caption{Edge Hardware Feasibility Benchmark (single-thread CPU, batch size 1; CYBHi rows scored within-phase A1). Weight/activation and INT8 serialization details are given in Section~\ref{sec:experiments}; energies use the CMOS model of that section. FP32 Baseline $=$ FP32 student (P1) at standard width.}
\label{tab:edge_summary}
\centering
\resizebox{\textwidth}{!}{%
\begin{tabular}{llccccc cc}
\toprule
\textbf{Regime} & \textbf{Dataset} & \textbf{Performance} & \textbf{Weight (KB, Flash)} & \textbf{Act. RAM (KB, SRAM)} & \textbf{Flash+SRAM (KB)} & \textbf{Latency (ms)} & \textbf{BOP Ratio} & \textbf{Est. Energy ($\mu\text{J}$)} \\
\midrule
FP32 Baseline & Heartprint & 90.60\% Rec ID & 491.3 & 17.0 & 508.3 & $0.94 \pm 0.42$ & 0.0\% & 9.25 \\
INT8 PTQ & Heartprint & 90.60\% Rec ID & 281.8 & 17.0 & 298.8 & $1.15 \pm 0.37$ & 0.0\% & 0.90 \\
\textbf{BitECG (Proposed)} & \textbf{Heartprint} & \textbf{88.46\% Rec ID} & \textbf{291.0} & \textbf{17.0} & \textbf{308.0} & $\mathbf{1.56 \pm 0.50}$ & \textbf{97.0\%} & \textbf{0.42} \\
\midrule
FP32 Baseline & ECG-ID & 80.74\% Rec ID & 377.0 & 33.5 & 410.5 & $1.21 \pm 0.47$ & 0.0\% & 18.09 \\
INT8 PTQ & ECG-ID & 79.26\% Rec ID & 227.3 & 33.5 & 260.8 & $1.64 \pm 0.43$ & 0.0\% & 1.75 \\
\textbf{BitECG (Proposed)} & \textbf{ECG-ID} & \textbf{81.48\% Rec ID} & \textbf{176.7} & \textbf{33.5} & \textbf{210.2} & $\mathbf{1.78 \pm 0.54}$ & \textbf{97.5\%} & \textbf{0.73} \\
\midrule
FP32 Baseline & CYBHi (A1) & 91.80\% Rec ID & 351.8 & 66.4 & 418.2 & $0.43 \pm 0.07$ & 0.0\% & 35.82 \\
INT8 PTQ & CYBHi (A1) & 91.80\% Rec ID & 215.6 & 66.4 & 282.0 & $0.61 \pm 0.08$ & 0.0\% & 3.47 \\
\textbf{BitECG (Proposed)} & \textbf{CYBHi (A1)} & \textbf{91.80\% Rec ID} & \textbf{151.6} & \textbf{66.4} & \textbf{218.0} & $\mathbf{2.50 \pm 0.54}$ & \textbf{97.8\%} & \textbf{1.36} \\
\bottomrule
\end{tabular}%
}
\end{table*}

% -------------------------------------------------------------
% FIGURE 2: PARETO FRONTIERS (ACCURACY VS MEMORY & LATENCY)
% -------------------------------------------------------------
\begin{figure*}[t]
\centering
\begin{subfigure}[b]{0.49\linewidth}
    \centering
    \includegraphics[width=\linewidth]{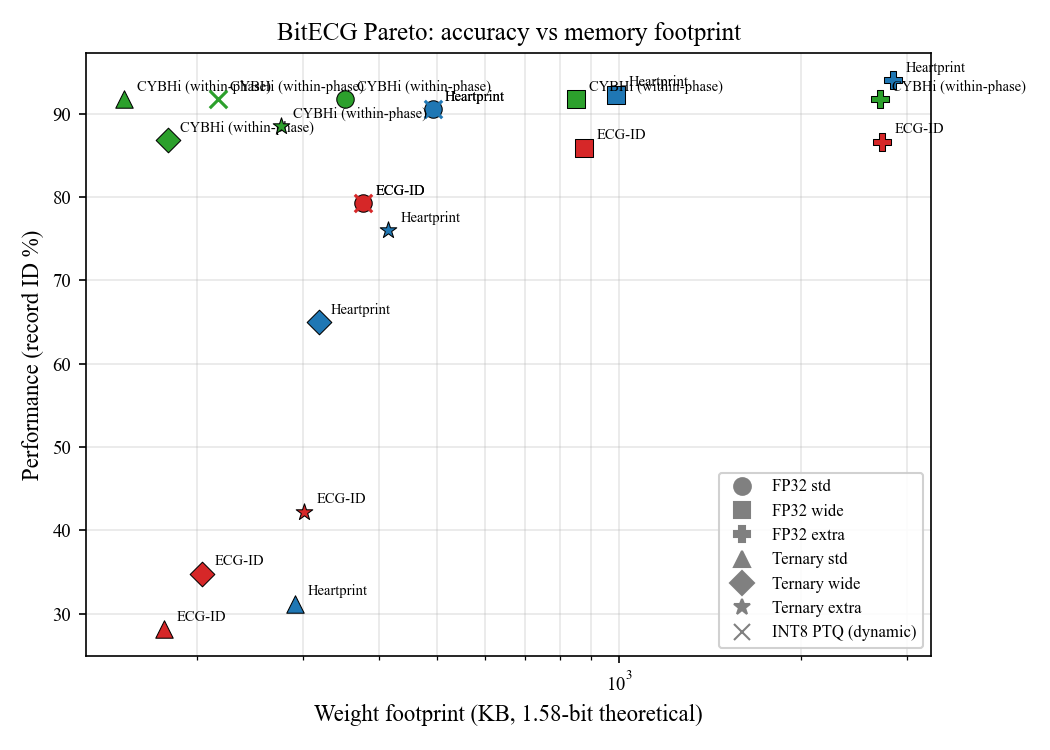}
    \caption{Accuracy vs. Weight Storage}
    \label{fig:pareto_memory}
\end{subfigure}
\hfill
\begin{subfigure}[b]{0.49\linewidth}
    \centering
    \includegraphics[width=\linewidth]{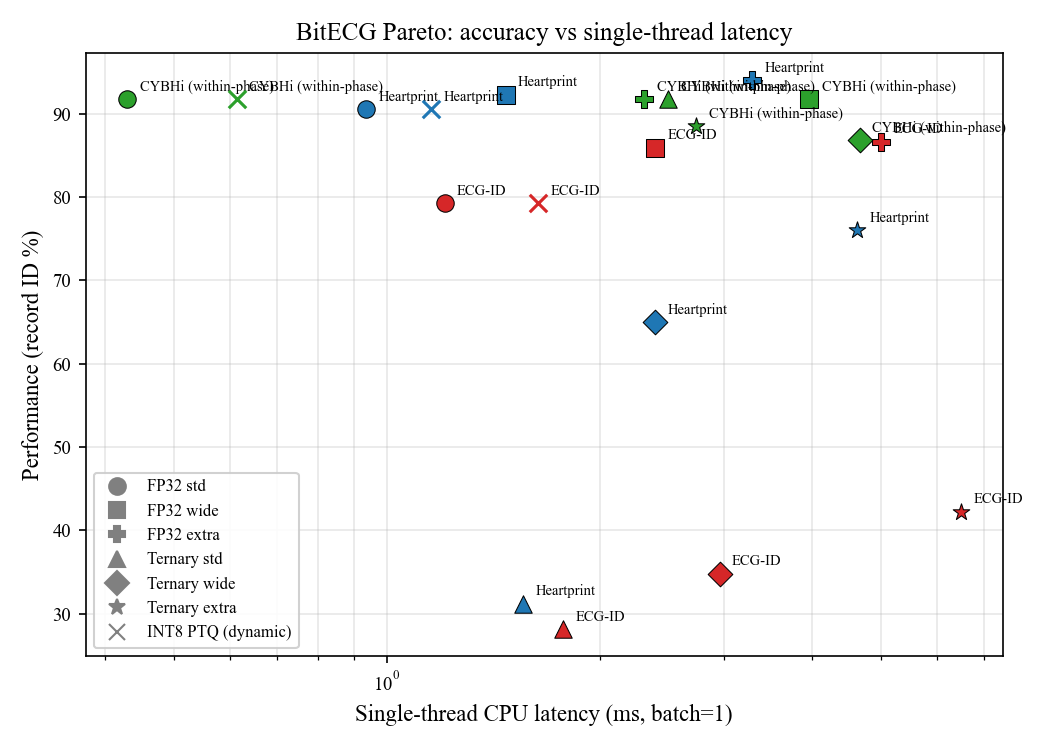}
    \caption{Accuracy vs. Single-Thread Latency}
    \label{fig:pareto_latency}
\end{subfigure}
\caption{Pareto frontier analysis across FP32, INT8 PTQ, and BitECG variants (CYBHi points, green, use its within-phase protocol, Table \ref{tab:cybhi_results}). BitECG stays within MCU SRAM/Flash budgets while retaining near-FP32 accuracy.}
\label{fig:pareto}
\end{figure*}

% -------------------------------------------------------------
% FIGURE 3: THEORETICAL ENERGY PER HEARTBEAT
% -------------------------------------------------------------
% [camera-ready] Fig. 5 (energy bars) removed: duplicates Table IV.

\subsection{Hardware Resource Profiling}
Fig.~\ref{fig:pareto} and Table \ref{tab:edge_summary} summarize the hardware picture; the simulated profile remains within MCU constraints:
\begin{itemize}
    \item \textbf{Memory.} BitECG needs $151.6\text{--}291.0~\text{KB}$ of \emph{Flash} weights and $17.0\text{--}66.4~\text{KB}$ of peak \emph{SRAM} activation buffers; the combined footprint ($218.0\text{--}308.0~\text{KB}$) stays below $310~\text{KB}$, within 512~KB Flash / 256~KB SRAM MCU limits.
    \item \textbf{Computation.} \textbf{97.0\%--97.8\%} of all MAC operations become ternary BOPs.
    \item \textbf{Latency.} Single-thread CPU latency stays at or below $2.50~\text{ms}$ per heartbeat at standard width, comfortably real-time at physiological beat rates ($< 250~\text{BPM} \equiv 240~\text{ms}$ inter-beat window).
    \item \textbf{Energy.} With the CMOS model, BitECG reduces theoretical inference energy by \textbf{$22.0\times$--$26.3\times$} over the FP32 baseline ($0.42/0.73/1.36~\mu\text{J}$ vs $9.25/18.09/35.82~\mu\text{J}$ on Heartprint/ECG-ID/CYBHi), and remains \textbf{$2.1\times$--$2.6\times$} below the INT8 PTQ baseline (0.90/1.75/3.47~$\mu$J) while exceeding or matching its accuracy.
\end{itemize}

\subsection{Ablation Study (Lever Decomposition)}
To isolate each refinement, the design levers are applied incrementally on standard-width models.

\begin{table*}[h]
\caption{Lever Decomposition of BitECG (Standard Width). CYBHi uses its within-phase protocol (A1); Heartprint/ECG-ID use the record-isolated protocol. The first two rows are plain scoring; subsequent rows add whitening/rejection and training refinements; the last row is the FP32 student under the same whitened scoring.}
\label{tab:ablation}
\centering
\begin{tabular}{lccc}
\toprule
\textbf{Configuration / Step} & \textbf{Heartprint ID} & \textbf{ECG-ID ID} & \textbf{CYBHi ID (A1)} \\
\midrule
Baseline Ternary (uncleaned, plain) & 31.20\% & 28.15\% & 30.77\% \\
+ Quality Gate + Re-alignment (clean, plain) & 32.48\% & 30.37\% & 39.34\% \\
+ Embedding Whitening + Conf. Rejection & 87.61\% & 79.26\% & 90.16\% \\
+ Training Practices (no wide-teacher KD) & 88.03\% & 76.30\% & 88.52\% \\
\textbf{+ Full Recipe (Incl. Wide-teacher KD)} & \textbf{88.46\%} & \textbf{81.48\%} & \textbf{91.80\%} \\
\midrule
\textit{FP32 Student Reference (Same Scoring)} & \textit{90.60\%} & \textit{80.74\%} & \textit{91.80\%} \\
\bottomrule
\end{tabular}
\end{table*}

% [camera-ready] Fig. 6 (lever-decomposition bars) removed: duplicates Table V.

Table \ref{tab:ablation} shows that the levers combine additively: whitening plus confidence rejection accounts for the dominant share (+49 to +55 points), data cleaning adds +1.3 to +8.6, and training practices add +0.4 to +5.2:
\begin{itemize}
    \item \textbf{Data-side cleaning (+1.3 to +8.6 pts):} rejecting beats whose correlation with the record's own median template falls below 0.6 and enforcing $\pm 5$~sample fiducial re-alignment lifts plain-protocol accuracy from 31.20\%/28.15\% to 32.48\%/30.37\% (Heartprint/ECG-ID), and from 30.77\% to 39.34\% on CYBHi A1 (larger earlier gains were a gallery-normalization artifact and were reverted).
    \item \textbf{Scoring-side whitening + confidence rejection (+49 to +55 pts):} PCA whitening expands the collapsed low-rank ternary embedding space before cosine voting, taking the same models to 87.61\%/79.26\%/90.16\%; FP32 does not rely on this step but is scored identically for a controlled comparison. Confidence rejection (best gallery similarity $\geq 0.25$) drops only low-confidence probe \emph{beats} before the record vote; it never discards a whole probe record, so the reported record-level accuracy is at 100\% coverage and is directly comparable to the non-rejecting FP32 baselines.
    \item \textbf{Training-side practices (+0.4 to +5.2 pts):} supervised contrastive learning and QAT-phase student-embedding distillation stabilize ternary fine-tuning; on CYBHi the no-KD recipe dips below whitening-only (88.52\% vs 90.16\%) and wide-teacher KD adds +3.3 pts (88.52\% $\rightarrow$ 91.80\%), versus +0.4 to +5.2 pts on Heartprint/ECG-ID (88.03\%/76.30\% $\rightarrow$ 88.46\%/81.48\%). The 2$\times$-width teacher is FP32 and used only as a distillation signal, never at inference; quantizing it is left as future work, since the KD increment ($\le$5.2 pts) is small next to whitening's $>$49 pts.
\end{itemize}

\section{Conclusion}
\label{sec:conclusion}
We presented \textbf{BitECG}, an ultra-compact 1.58-bit ternary 1D CNN for real-time ECG biometrics. With QAT, population recalibration, beat quality gating, and embedding whitening, it reaches \textbf{88.46\%} record identification on Heartprint and \textbf{81.48\%} on ECG-ID, at or near the FP32 student ($-2.1$/$+0.7$~points), and \textbf{91.80\%} on CYBHi within-phase, at or near FP32 parity; record-level EER is \textbf{2.9\%/5.1\%} on Heartprint/ECG-ID, whereas CYBHi cross-phase EER is \textbf{30.0\%/32.1\%} (FP32: 28.7\%/32.0\%), confirming that session shift, not quantization, dominates the residual difficulty. Single-thread profiling confirms $\ge$97\% ternary operations, a footprint under 310~KB, $\le$2.50~ms per heartbeat at standard width, and a $22\times$--$26\times$ theoretical energy reduction. These numbers come from a workstation-CPU simulation, so next steps target real deployments and higher accuracy.

\textbf{Limitations and next steps.} No physical-device measurement is reported: latency, memory, and energy come from a single-thread CPU proxy, and preprocessing is excluded. A Raspberry Pi 4 / Cortex-M port with hardware counters and power measurements, including end-to-end enrollment and identification on continuous streams, is the immediate next step; longer term, BitECG will be compiled into native LUT kernels.

\textbf{Representation and privacy-aware training.} Gramian Angular Fields (GAF) encode each beat as a 2-D angular image and may recover accuracy on the plain scoring path, while federated learning can train BitECG across device-local records without sharing raw signals; both fit the same ternary pipeline.

\textbf{Standardized cross-session evaluation.} Following Parvan et al.,\cite{parvan2026} we plan explicit cross-session Heartprint (S1$\rightarrow$S2) and ECG-ID (session-gap) runs and will quantify the residual gap whitening + rejection closes under temporal splits.

\section*{Acknowledgment}
This work was supported by the PRFU project titled ``Un syst\`eme de sant\'e intelligent et s\'ecuris\'e pour la surveillance, la pr\'ediction et la d\'etection des maladies'' under grant number C00L07ES060120230002.

\bibliographystyle{IEEEtran}
\bibliography{references}

\end{document}